\pdfoutput=1

\documentclass[letterpaper, 10 pt, conference]{ieeeconf}

\IEEEoverridecommandlockouts
\usepackage{amsmath}
\usepackage{amssymb}
\usepackage{graphicx}
\usepackage{booktabs}
\usepackage{multirow}
\usepackage{array}
\usepackage{xcolor}

\newcommand{\method}{CoIntent}

\title{\LARGE \bf
CoIntent: A Mixture of Intent-Skill Experts for Vision-Language Robotic Manipulation}

\author{Min-Jae Kim$^{1,2}$, ChangJu Lee$^{1,2}$, Seongmin Kim$^{1,2}$, Jinuk Jeong$^{3}$,
Jaeyoung Han$^{4,5,*}$, and Won-Suk Kim$^{1,2,*}$%
\thanks{This work has been submitted to the IEEE for possible publication.
Copyright may be transferred without notice, after which this version may no longer be accessible.}%
\thanks{\raggedright $^{1}$Department of Computer Engineering and $^{2}$Center for Artificial Intelligence Research,
Pusan National University, Busan, Republic of Korea
(e-mail: {\tt\small ysicka@pusan.ac.kr}; {\tt\small busbtvi@pusan.ac.kr}; {\tt\small dan1626@pusan.ac.kr}; {\tt\small wonsukkim@pusan.ac.kr}).}%
\thanks{\raggedright $^{3}$Core Robotics Co., Ltd., Busan, Republic of Korea (e-mail: {\tt\small jujeong@core-robotics.kr}).}%
\thanks{\raggedright $^{4}$Department of Future Automotive Engineering and $^{5}$Institute of Intelligent Vehicle,
Kongju National University, Republic of Korea (e-mail: {\tt\small hjyt11@kongju.ac.kr}).}%
\thanks{$^{*}$Corresponding authors: Won-Suk Kim and Jaeyoung Han.}%
}

\begin{document}
\bstctlcite{IEEEexample:BSTcontrol}

\maketitle
\thispagestyle{empty}
\pagestyle{empty}

\begin{abstract}
Many real-world manipulation tasks require a robot to satisfy several control objectives at once, and their relative importance changes as the task progresses. Hierarchical policies that execute one stage-wise skill at a time fix this balance inside each skill, so every new combination of objectives requires new demonstrations. We present \method{}, which defines Intent Skills that each address a single control objective and uses a Skill Router to mix them with state-dependent continuous weights. Intent Skills are trained with reinforcement learning, reused across tasks, and added to the library only when an objective cannot be expressed by the existing skills. From the language instruction and the current observation, the Skill Router infers the task and its progress and sets the mixing ratio over all skills at every step. On four manipulation tasks, \method{} performs all tasks with a single policy (one per tray transport speed) and achieves higher success rates than imitation-learning and VLA-based policies trained on the same data. It also better retains its performance when the position and shape of the target change, which we attribute to each skill regenerating its fine-grained motion from the current state. Finally, because the Skill Router assigns weight only to the skills it needs, the library can be extended with new skills while the existing skills remain unchanged.
\end{abstract}

\section{INTRODUCTION}
Many real-world manipulation tasks require a robot to satisfy multiple control objectives simultaneously. A robot carrying a loaded tray must correct its orientation to keep the load upright while moving toward the goal, and the relative importance of the two objectives changes continuously with the transport speed and the state of the load. A policy should therefore handle both objectives on the same time scale while adjusting their balance according to the state.

A widely used approach divides a task into execution stages such as reaching, grasping, and transporting, learns a skill for each stage, and lets a high-level policy select the skills in sequence~\cite{quest, atomicvla, lilovla}. Because each skill covers only one stage, learning is efficient, and skills can be readily reused in other tasks or complemented with new ones.

However, a stage-wise skill is closer to a behavior pattern that bundles several objectives than to a single control objective. Reaching while avoiding obstacles and reaching while balancing a load both belong to the ``reach'' stage, yet each couples goal-directed motion with a different auxiliary objective. Because this coupling is fixed inside the skill, the high-level policy can choose which skill to execute but can hardly adjust the balance among objectives according to the state. Moreover, every new combination of existing objectives requires collecting and segmenting new demonstrations and training a new skill~\cite{primitivevla, atomvla, atomicskilllib}, so the number of required skills grows combinatorially with the number of objectives.

Policy composition provides an alternative by combining multiple policies into compound behaviors~\cite{composablerl, johannink2019residual, mcp, cheng2021rmpflow}. However, existing methods do not generally combine independently trained, goal-conditioned policies for individual control objectives with learned state-dependent mixing. This limits the ability to reuse existing skills for new combinations of objectives without retraining them.

\begin{figure}[t]
\centering
\includegraphics[width=1.0\linewidth]{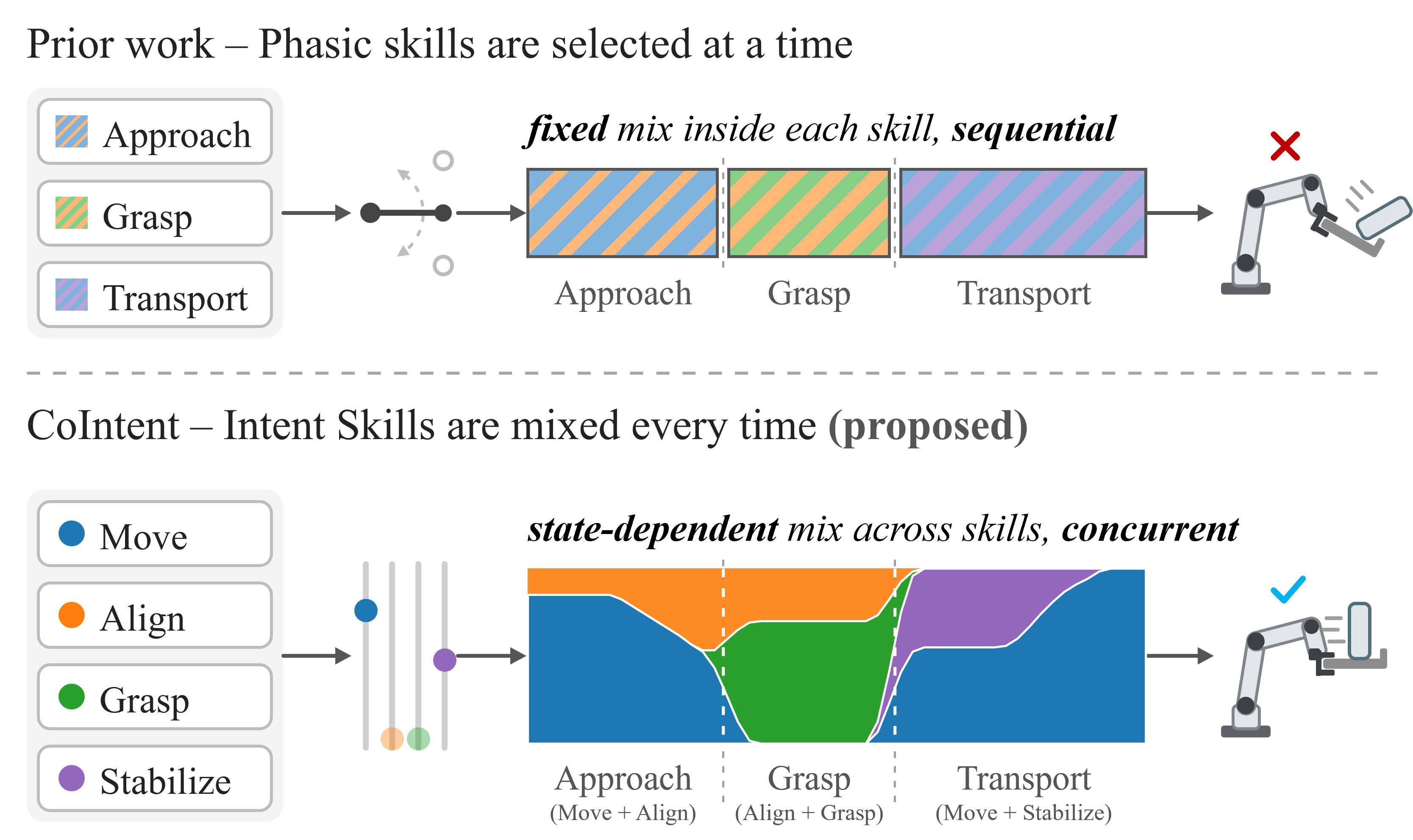}
\caption{Stage-wise skill policies execute one skill at a time, each bundling several objectives at a fixed ratio; \method{} executes multiple Intent Skills concurrently and varies their ratio with the state.}
\label{fig:decomp}
\end{figure}

In this work, we propose \method{}, which defines skills at the level of individual control objectives and learns their state-dependent mixing ratio (Fig.~\ref{fig:decomp}). Each skill carries out one distinct intent, such as moving to a goal, correcting orientation, or aligning the grasp pose. We call this unit, larger than a joint-level motion primitive but smaller than a task stage, an \emph{Intent Skill}. Intent Skills are not obtained by decomposing a particular task; they are defined in advance to be reused across tasks, and a new one is added to the library only when an objective cannot be represented by combining the existing skills. Each Intent Skill is a goal-conditioned policy trained with reinforcement learning (RL) that, instead of replaying a fixed trajectory, recomputes a goal-directed command from the current state at every control cycle.

At every step, the Skill Router assigns continuous weights to the Intent Skills, and their outputs are combined as a weighted sum in a shared command space. Because different objectives may produce conflicting commands, the router learns their state-dependent balance from the compound-task reward. During tray transport, for example, it increases the weight of Move when the load is stable and Stabilize when the load sways. New combinations of existing objectives therefore require learning only the router's mixing policy, without retraining the skills.

We evaluate \method{} on four tasks that require multiple concurrent control objectives: transporting a tray without letting the load fall down (Loaded-Tray Pick-Place), opening doors with various handles (Varied-Handle Door Opening), retrieving an object from between posts that easily fall over (Cluttered Shelf Retrieval), and a faster variant of tray transport. A single \method{} model for all tasks achieves higher success rates on every task than QueST~\cite{quest}, Diffusion Policy~\cite{diffusionpolicy}, and $\pi_{0.5}$-DROID~\cite{pi05} trained on the same data, including baselines trained per task. Under conditions that strongly require concurrency, it also clearly outperforms a MAPLE-style policy~\cite{maple} that selects one of the same skills at each decision. Our contributions are as follows:
\begin{itemize}
\item \textbf{Objective-centric hierarchical skill composition architecture:}
We define Intent Skills as goal-conditioned policies, each trained with RL on its own reward for a single control objective, and propose an architecture in which the Object Translator determines \emph{where}, the Skill Router \emph{how much}, and the Intent Skills \emph{how}. By delegating explicit goal estimation and goal-directed control to separate modules, the Skill Router learns to coordinate objectives rather than predict target poses or low-level robot actions, continuously adjusting per-skill weights in a shared command space.

\item \textbf{RL of a low-dimensional skill-composition policy and vision-language distillation:}
With the Intent Skills frozen, the Skill Router is trained with RL on privileged state, and its action space consists only of per-skill mixing weights rather than goals or robot commands. Both the RL problem and the subsequent distillation target therefore remain low-dimensional, yielding a single vision-language policy that performs multiple manipulation tasks without human demonstrations.

\item \textbf{Task-adaptive skill activation and incremental library extension:}
Since each skill recomputes its command from the estimated goal at every step, the same library remains usable when the shape and placement of the target change. Since each skill is trained independently on its own reward, a new control objective can be added by training only the corresponding skill and updating the router, without retraining existing skills. Experiments demonstrate improved retention under out-of-distribution goal changes, cross-task activation of shared skills, and stable performance when less relevant skills are added to the library.
\end{itemize}

\section{RELATED WORK}

\subsection{Hierarchical Skill Policies and Mixture-of-Experts VLA}

Hierarchical robot policies decompose complex tasks into reusable skills. The options framework~\cite{sutton1999options} formalized temporally extended actions, SayCan~\cite{saycan} sequences predefined skills with a language model, AtomicVLA~\cite{atomicvla} reuses and extends per-atomic-skill experts through a Skill-Guided MoE, and LiLo-VLA~\cite{lilovla} links object-centric interaction policies with a transport module for long-horizon manipulation. Other work segments skills from demonstrations or builds skill libraries~\cite{primitivevla, atomvla, atomicskilllib}. These methods are effective for decomposing and reusing execution units, but when one skill couples several control objectives, the weight of each objective is difficult to adjust independently.

Mixture-of-Experts (MoE)~\cite{shazeer2017moe} has also been used to extend VLA models~\cite{pi0, pi05}, e.g., by decoupling expert selection from expert weighting in the action decoder (AdaMoE~\cite{adamoe}) or by adding force-aware experts for contact-rich tasks (ForceVLA~\cite{forcevla}). These experts, however, are neural modules for internal feature processing or action generation rather than policies that pursue independent control objectives, whereas our experts are Intent Skills defined by control objectives and composed in a shared command space.

\subsection{Imitation Learning for Manipulation}

Imitation learning (IL) learns complex manipulation behaviors from demonstrations, e.g., through action chunking (ACT~\cite{act}), latent skill representations (QueST~\cite{quest}), or expressive action distributions (Diffusion Policy~\cite{diffusionpolicy} and flow-matching VLAs~\cite{pi0}). Demonstration-based action prediction can, however, suffer from covariate shift at execution~\cite{dagger}, and new control objectives or their combinations require additional data. \method{} also distills its final vision-language policy by imitation, but it imitates per-skill mixing weights rather than robot actions or action chunks; since goal estimation and low-level control are delegated to the Object Translator and the RL-trained Intent Skills, the final policy only learns a low-dimensional skill combination.

\subsection{Reinforcement Learning and Policy Composition}

RL learns policies from rewards without human demonstrations, but high-dimensional action spaces and long horizons make exploration difficult in complex manipulation~\cite{curriculumsurvey}. Prior work fine-tunes IL policies with RL~\cite{reinflow} or structures exploration with parameterized action primitives~\cite{maple, raps}; primitive-selection methods, however, execute a single primitive at each decision rather than combining multiple objectives concurrently.

Policy composition more directly addresses concurrent objectives. Task-priority control~\cite{siciliano1991taskpriority} coordinates objectives through null-space projection, while RMPflow~\cite{cheng2021rmpflow} combines task-space motion policies using geometric metrics, typically with explicitly designed policies and metrics. Composable RL~\cite{composablerl} combines learned value functions, whereas Residual RL~\cite{johannink2019residual} and SteadyTray~\cite{steadytray} learn corrective policies on top of base controllers, generally for specific tasks.

MCP~\cite{mcp} is the most closely related approach, composing jointly learned motion primitives through state-dependent multiplicative weighting. Unlike MCP, CoIntent uses independently trained, goal-conditioned policies specialized for individual control objectives. With explicit goal estimation and execution delegated to separate modules, the Skill Router learns only the mixing weights from the compound-task reward, while the skills remain frozen. The contribution is therefore not a new composition operator, but a modular architecture combining objective-centric skill learning, low-dimensional coordination, and goal-conditioned execution for reusable manipulation.
\section{PROBLEM FORMULATION}
\label{sec:problem}

\subsection{Concurrent-Objective Manipulation Task}
We formulate a manipulation task specified by a language instruction $l \in \mathcal{L}$ as a partially observable Markov decision process (POMDP). The robot is a 7-DoF Franka Panda, and the action $a_t = (\delta x_t,\, a_t^{\mathrm{grip}})$ consists of a relative end-effector (EE) pose displacement $\delta x_t \in \mathbb{R}^6$ and a gripper command $a_t^{\mathrm{grip}}$. EE commands are converted to joint position targets via differential IK and tracked by a PD controller at $f_L = 20$\,Hz, and task success is defined by a reward $r(s_t, l)$ on the environment state $s_t$. In a concurrent-objective task, two or more sub-goals must be satisfied at the same time; in $T_{tray}$, for instance, the tray must be kept level while moving to the goal, since moving alone tilts the load.

\textbf{Asymmetric observation.} At deployment, the policy observes only $o_t = (I_t^{\mathrm{side}},\, q_t)$: a side-view RGB image and proprioception (joint and EE poses, gripper state). The privileged state $s_t$, including 6D object poses and contacts, is available only during training in simulation~\cite{lbc}. We assume that the task-relevant objects lie in the camera view.

\subsection{Skill-Composed Action Space}
The policy composes a pretrained skill library $\mathcal{K} = \{\pi_i\}_{i=1}^{K}$ consisting of arm skills $\mathcal{K}_{\mathrm{arm}}$, which output EE displacements, and gripper skills $\mathcal{K}_{\mathrm{grip}} = \{\text{Grasp}, \text{Release}\}$. Each skill is a frozen policy $a_t^i = \pi_i(x_t^i;\, g_t)$ conditioned on goal parameters $g_t$, and its input $x_t^i$ is in most cases the EE--goal relative pose (Table~\ref{tab:skills}). Since all arm skills output EE displacements in the same frame, the arm command is their weighted sum,
\begin{equation}
\delta x_t = \sum_{i \in \mathcal{K}_{\mathrm{arm}}} w_t^i\, a_t^i, \quad
w_t \in \Delta^{K-1},
\label{eq:mix}
\end{equation}
while the binary gripper command is not mixed (Sec.~\ref{sec:skills}). With a short control period and small $\delta x_t$, \eqref{eq:mix} approximates pursuing the goals of all skills simultaneously. The approximation holds well when the sub-goals act mainly on different components (e.g., translation and rotation); conflicting commands may cancel out, and the simplex constraint scales each command by its weight. \method{} does not limit the number of mixed skills and lets the router learn these interactions from reward; the learned router nonetheless concentrated its weight on a few skills at each step (Sec.~\ref{sec:e4}).

Because of its inference cost, the VLM is updated only at rate $f_H$, while the router updates the weights at $f_R\,(f_H < f_R < f_L)$ from the latest VLM feature $h$ and $o_t$; the weights are held for $M = f_L / f_R$ steps, but each skill recomputes its command at every step, so goal tracking runs at $f_L$.

\subsection{Objective}
Our goal is to find a high-level policy $\pi_H$, consisting of the VLM, the Skill Router, and the Object Translator, that determines skill weights and parameters from deployment observations and the language instruction alone:
\begin{equation}
\begin{aligned}
\pi_H^{*} &= \arg\max_{\pi_H}\; \mathbb{E}_{l \sim p(l)}\, \mathbb{E}_{\pi_H}\!\left[\sum_{t} \gamma^t r(s_t, l)\right], \\
(w_t, g_t) &\sim \pi_H(\cdot \mid o_{\le t}, l),
\end{aligned}
\end{equation}
where $p(l)$ is the distribution of instructions over the target tasks. The skill library $\mathcal{K}$ and the VLM are frozen, and we assume that $h$ suffices to distinguish tasks and scenes.

\section{METHOD}
\label{sec:method}

\begin{figure*}[t]
\centering
\includegraphics[width=0.78\textwidth]{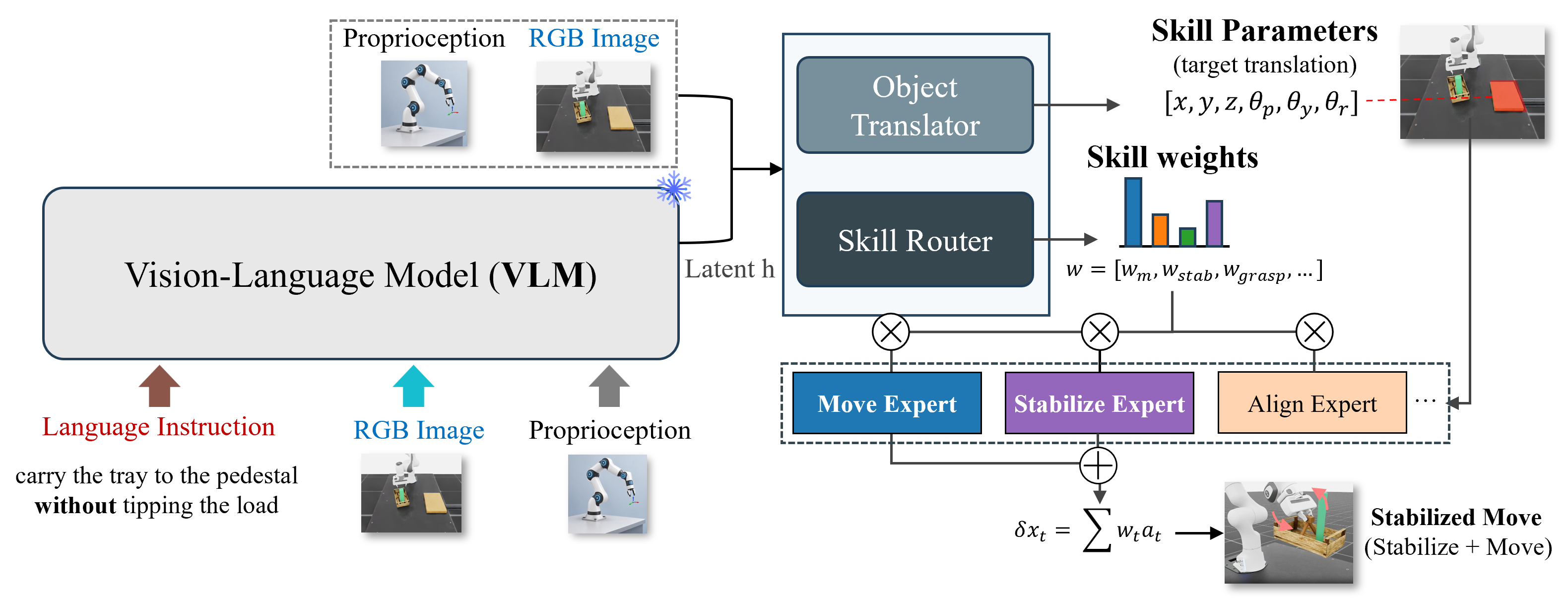}
\caption{Inference structure of \method{}. From the frozen VLM feature $h$ and the observation, the Skill Router outputs mixing weights and the Object Translator outputs goal parameters for the frozen Intent Skills.}
\label{fig:overview}
\end{figure*}

As shown in Fig.~\ref{fig:overview}, a frozen VLM~\cite{paligemma2} encodes the image and the instruction into a feature $h$, from which, together with the robot state, the Skill Router determines the mixing weight of each skill. The Object Translator estimates the goal parameters from the current observation, each Intent Skill generates commands conditioned on them, and the skill outputs are composed with the router's weights in the shared command space.

\subsection{Intent Skill Experts}
\label{sec:skills}

An Intent Skill is a goal-conditioned policy that carries out a single intent (control objective), such as moving to a goal or stabilizing a load. No single skill completes a task, but since all skills output to the shared command space, mixing them yields compound behaviors such as moving while protecting the load. All tasks share one library of common skills (Move, Align, Grasp, Release) and skills added for objectives that the common skills cannot satisfy (Stabilize, Compliance, Spacing; Table~\ref{tab:skills}). The latter were introduced for $T_{tray}$, $T_{door}$, and $T_{shelf}$, respectively, but are not tied to those tasks; the router mixes over the entire library in every task (Sec.~\ref{sec:e4}). The gripper follows whichever of Grasp and Release has the larger weight above a threshold, and holds until the opposite skill is selected.

\textbf{Skill observations.} Skills use only inputs available at deployment: proprioception, the EE--goal pose computed from the estimated goal $\hat{g}_t$, and, for Spacing, the side-view image. Privileged information (load tilt, hinge state, obstacle poses) enters only the rewards and the critic; e.g., Stabilize observes the EE (tray) orientation, not the load.

\begin{table}[t]
\caption{Skill library. All skills except Grasp and Release output 6D EE displacements. Prop.: proprioception; Obj.: EE--goal relative 6D pose.}
\label{tab:skills}
\centering
\footnotesize
\setlength{\tabcolsep}{2.5pt}
\begin{tabular}{@{}llll@{}}
\toprule
Skill & Role & Input & Key reward \\
\midrule
Move       & Move to goal      & Prop., Obj. & EE--goal distance \\
Align      & Align grasp pose  & Prop., Obj. & EE--goal orientation error \\
Grasp      & Close gripper     & --          & -- (scripted) \\
Release    & Open gripper      & --          & -- (scripted) \\
Stabilize  & Keep load upright & Prop.       & Load tilt, load falling \\
Compliance & Follow hinge axis & Prop.       & Hinge following, grasp hold \\
Spacing    & Keep clearance    & RGB         & Obstacle clearance \\
\bottomrule
\end{tabular}
\end{table}

\subsection{Skill Router}
The Skill Router outputs per-skill logits $z_t \in \mathbb{R}^K$, and the mixing weights are a softmax over all skills, $w_t = \mathrm{softmax}(z_t)$. The arm command mixes the outputs of all arm skills according to \eqref{eq:mix} (dense routing); restricting the mixture to the top-$k$ skills is studied in Sec.~\ref{sec:ablation}.

\subsection{Training Pipeline}

\begin{figure*}[t]
\centering
\includegraphics[width=0.9\textwidth]{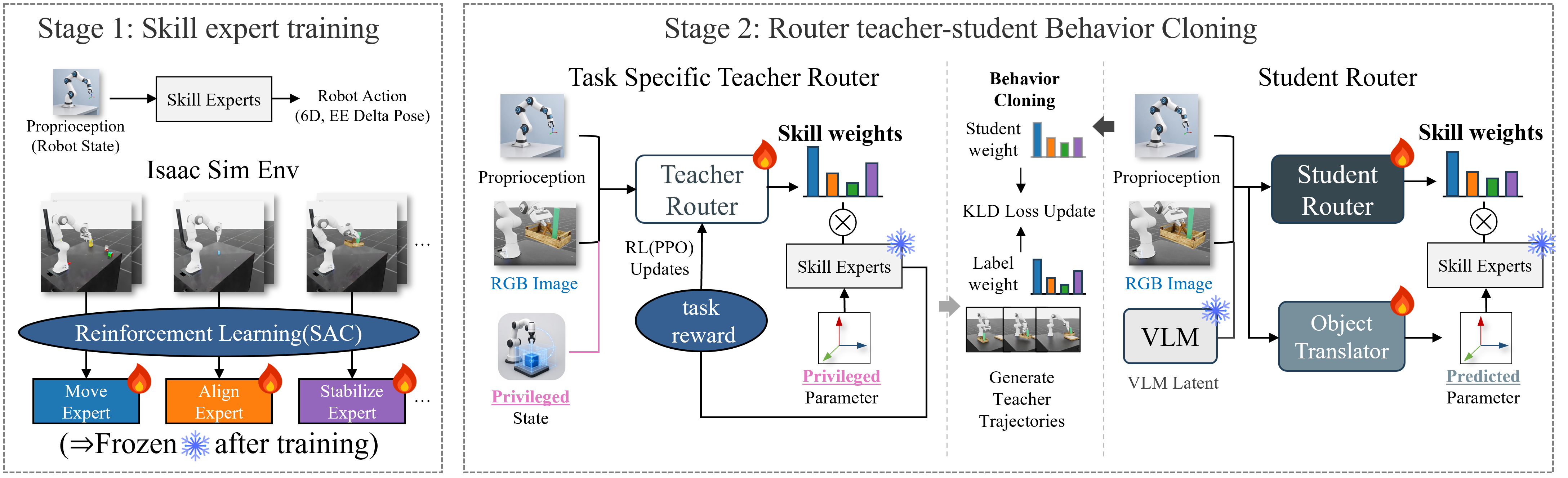}
\caption{Two-stage training of \method{}. Stage~1: Intent Skills are trained with RL and frozen. Stage~2: per-task $R_{teacher}$s are trained with RL on privileged state and distilled into a single $R_{student}$ for all four tasks; the Object Translator regresses ground-truth parameters (MSE).}
\label{fig:pipeline}
\end{figure*}

\method{} is trained in two stages (Fig.~\ref{fig:pipeline}).
\textbf{Stage 1: Intent Skills.}
The RL skills (Move, Align, Stabilize, Compliance, Spacing) are trained with SAC~\cite{sac} in Isaac Lab~\cite{isaaclab} (2{,}048 parallel environments, 20M steps per skill) using the rewards in Table~\ref{tab:skills}. Goals are sampled across the workspace so that no skill is tied to a specific task.

\textbf{Stage 2-A: Teacher Router.}
Skill weights and parameters cannot be supervised with human demonstrations, and learning them jointly with RL from images alone is difficult. We therefore train a per-task $R_{teacher}$ with RL on privileged state and distill it into a single deployable $R_{student}$~\cite{lbc, chen2021inhand}. Given the ground-truth parameters $g_t$, $R_{teacher}$ learns only ``which skills and how much,'' not ``where.''

\textbf{Stage 2-B: Student Router.}
$R_{student}$ imitates the teacher's weights from the VLM feature $h$, the robot state, and the camera image. A single model is trained on $R_{teacher}$ trajectories collected with action-noise injection~\cite{laskey2017dart} across the four tasks, using the objective
\begin{equation}
\mathcal{L}_{BC} = \mathbb{E}_{t}\left[ D_{\mathrm{KL}}\!\left( w_t^{\mathrm{T}} \,\Vert\, w_t^{\mathrm{S}} \right) \right].
\end{equation}

\textbf{Stage 2-C: Object Translator.}
Since ground-truth parameters are unavailable at deployment, a lightweight Object Translator predicts the gripper-frame grasp point and the goal position and orientation $\hat{g}_t$ from the camera image and the VLM feature. A single model for the four tasks is trained against simulator ground truth with $\mathcal{L}_{param} = \lVert \hat{g}_t - g_t \rVert_2^2$.

\section{EXPERIMENTS}
\label{sec:exp}

\subsection{Experimental Setup}
All experiments use a Franka Panda in Isaac Sim, with the VLM (PaliGemma~2 3B~\cite{paligemma2}) at 2\,Hz, the Skill Router and Object Translator at 10\,Hz, and the skills at 20\,Hz. On a single RTX A6000 GPU, $R_{teacher}$ (GRU, shaped task rewards) is trained per task with PPO~\cite{ppo} in 4{,}096 parallel environments for about 3\,h, and $R_{student}$ (GRU on pooled VLM/image features and proprioception) for about 4\,h. The Object Translator is a CNN regressor.

\textbf{Baselines.}
We compare with QueST~\cite{quest} (skill-based IL), Diffusion Policy~\cite{diffusionpolicy} (generative IL), $\pi_{0.5}$-DROID~\cite{pi05} (VLA), and MAPLE~\cite{maple} (skill-selection RL). The IL baselines receive agent-view and wrist-camera images and the robot state, and are trained on the same data as $R_{student}$: noise-injected rollouts of $R_{teacher}$ (6.1k/7.1k/1.8k for $T_{tray}$/$T_{door}$/$T_{shelf}$). $\pi_{0.5}$-DROID is the public DROID~\cite{droid} checkpoint (matching robot and cameras) fine-tuned with LoRA for 20k steps on 15\,Hz joint-velocity actions, executing 8 steps of each 15-step chunk; the other methods output 20\,Hz EE displacements, and all share the same joint-position PD controller. MAPLE-style selects one of our skills with continuous parameters (speed, gain, motion residual) and a holding duration at each decision, and is trained and distilled in the same way as \method{}, thus replacing mixing with selection under identical skills and inputs (the free EE primitive of the original MAPLE was excluded, as the policy collapsed onto it in $T_{shelf}$). \method{}, $\pi_{0.5}$-DROID, and MAPLE-style are single models for the four tasks; Diffusion Policy is trained per task, and QueST in both ways.

\begin{figure}[t]
\centering
\includegraphics[width=0.76\linewidth]{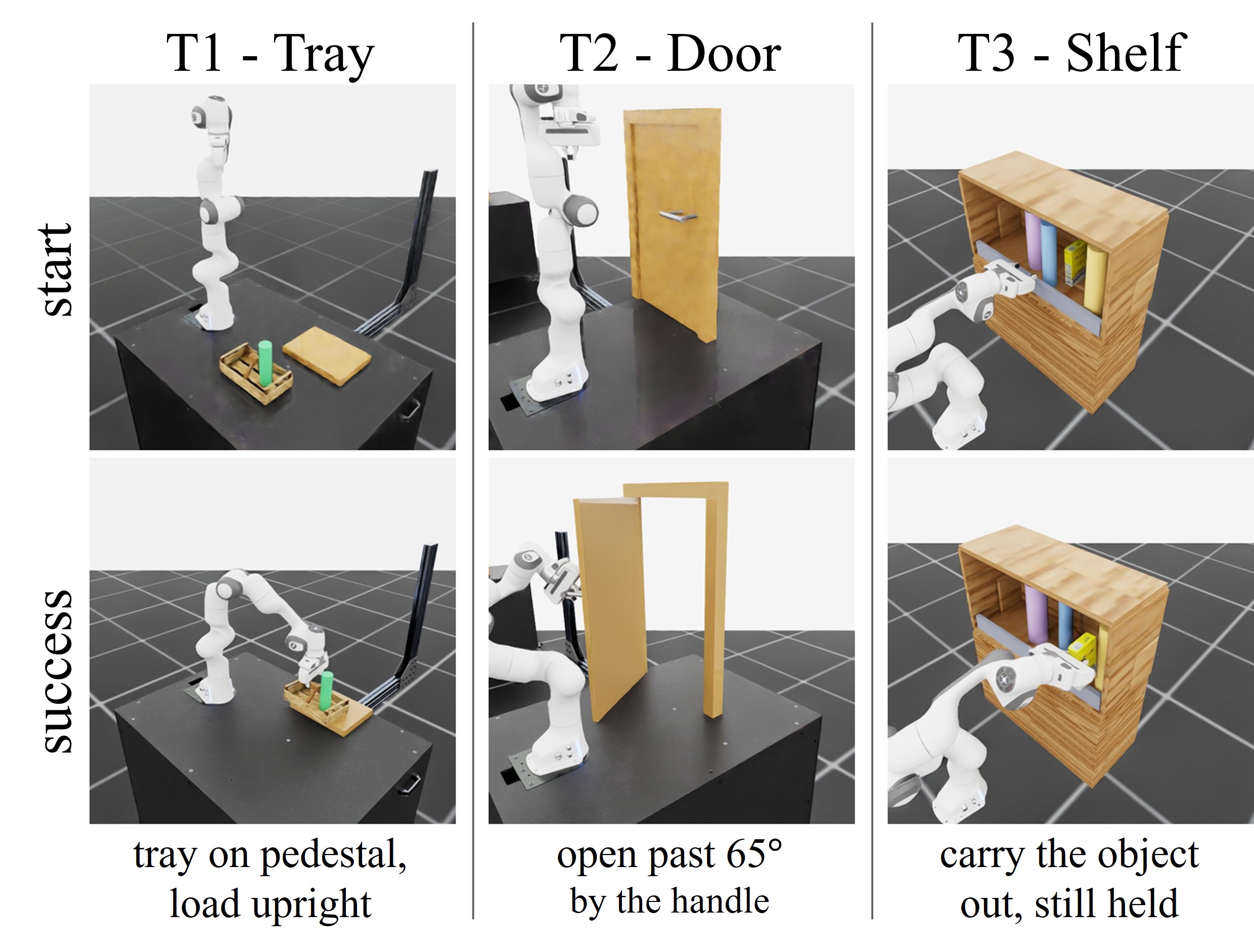}
\caption{Evaluation tasks. T1 -- Tray+ uses the T1 scene with a larger motion command.}
\label{fig:tasks}
\end{figure}

\textbf{Tasks.}
Each task requires two or more concurrent objectives and has a core skill for an objective that the common skills cannot satisfy (Fig.~\ref{fig:tasks}). T1 -- Tray ($T_{tray}$) carries a tall, unstable load (thin cylinder, 0.3\,kg, critical tilt angle 11.3$^\circ$) on a tray to a goal, requiring motion while keeping the tray level (Stabilize). T1 -- Tray+ ($T_{tray+}$) scales the translational command by 2.5$\times$ to emulate faster transport; the larger inertial forces demand more orientation correction, so this condition tests adaptation to a shift in the relative weight of objectives with the scene and skills fixed. T2 -- Door ($T_{door}$) opens a door beyond 65$^\circ$ via a vertical or horizontal handle at one of three heights, requiring grasp retention and hinge following (Compliance). T3 -- Shelf ($T_{shelf}$) retrieves a box from between posts that easily fall over, requiring motion to the goal and clearance from the posts (Spacing).

\textbf{Evaluation protocol.}
We count only the first episode of each parallel environment and, unless noted, use 2 seeds $\times$ 256 environments (512 episodes), reporting the mean$\pm$std across seeds or the episode-level Wilson 95\% confidence interval (CI). Seed configurations differ across experiments, so numbers for the same condition may vary slightly. Baselines are compared with a one-sided Fisher's exact test.

\subsection{E1: Comparison with Baselines}
\label{sec:e1}

\begin{table}[t]
\caption{Task success rates (mean$\pm$std across seeds)}
\label{tab:baseline}
\centering
\footnotesize
\setlength{\tabcolsep}{3pt}
\renewcommand{\arraystretch}{1.1}
\resizebox{\linewidth}{!}{%
\begin{tabular}{@{}lcccc@{}}
\toprule
Model & $T_{tray}$ & $T_{tray+}$ & $T_{door}$ & $T_{shelf}$ \\
\midrule
$\pi_{0.5}$-DROID~\cite{pi05}                         & 0.211$\pm$0.007 & 0.108$\pm$0.007 & 0.316$\pm$0.028 & 0.463$\pm$0.013 \\
QueST~\cite{quest}                                    & 0.482$\pm$0.002 & 0.041$\pm$0.003 & 0.363$\pm$0.017 & 0.441$\pm$0.028 \\
QueST$^{\dagger}$ ~\cite{quest}                       & 0.632$\pm$0.006 & 0.090$\pm$0.011 & 0.648$\pm$0.033 & 0.516$\pm$0.033 \\
Diffusion Policy$^{\dagger}$~\cite{diffusionpolicy}   & 0.857$\pm$0.014 & 0.000$\pm$0.000 & 0.430$\pm$0.022 & 0.609$\pm$0.044 \\
MAPLE-style~\cite{maple}                              & 0.615$\pm$0.025 & 0.186$\pm$0.019 & 0.855$\pm$0.006 & 0.660$\pm$0.006 \\
\midrule
\method{} ($k=1$)                                   & 0.748$\pm$0.008 & 0.232$\pm$0.014 & \textbf{0.965$\pm$0.017} & 0.445$\pm$0.011 \\
\textbf{\method{} (dense)}                          & \textbf{0.896$\pm$0.003} & \textbf{0.801$\pm$0.006} & \textbf{0.965$\pm$0.006} & \textbf{0.691$\pm$0.072} \\
\bottomrule
\end{tabular}}

\vspace{3pt}
\parbox{\linewidth}{\raggedright\scriptsize
$^{\dagger}$\,Per-task models; all others are single models for the four tasks. Two training seeds.}
\end{table}

\begin{figure}[t]
\centering
\includegraphics[width=\linewidth]{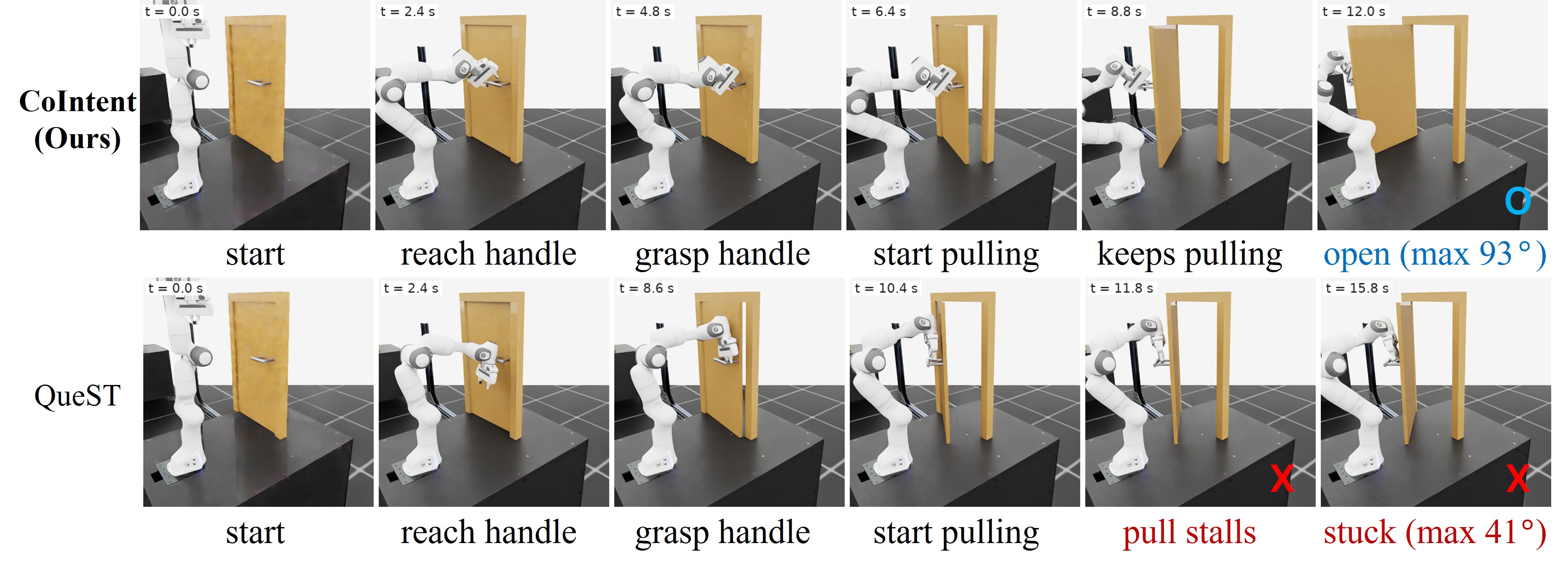}
\caption{Rollouts on $T_{door}$. Both grasp the handle and start pulling, but QueST stops at 41$^\circ$, whereas \method{} opens the door to 93$^\circ$.}
\label{fig:failure}
\end{figure}

\textbf{Success rates.}
Although $R_{student}$ is a single model (separate for $T_{tray}$ and $T_{tray+}$), it achieves a higher mean success rate than every baseline trained on the same data, including the per-task models (Table~\ref{tab:baseline}). The differences are significant against QueST and $\pi_{0.5}$ in all conditions ($p<10^{-4}$) and against Diffusion Policy on $T_{tray+}$ and $T_{door}$ ($p<0.001$); on $T_{tray}$ and $T_{shelf}$, the margins over Diffusion Policy are 3.9 and 8.2\,\%p. The gap to MAPLE-style on $T_{shelf}$ (0.691 vs.\ 0.660), however, lies within the seed-to-seed variation.
The largest gap appears on $T_{tray+}$, where all IL baselines drop to 0.108 or below, including Diffusion Policy, the best baseline on $T_{tray}$ (0.857), while $R_{student}$ maintains 0.801. MAPLE-style reaches 0.855 on $T_{door}$ but only 0.186 on $T_{tray+}$, comparable to $k=1$ (0.232; Sec.~\ref{sec:ablation}).

\textbf{Failure analysis.}
On $T_{door}$, the baselines moved the door in 68--98\% of the environments but fully opened it in only 38--69\% of them (Fig.~\ref{fig:failure}), whereas $R_{student}$ moved it in all environments and fully opened it in 96--97\%. The difference lies in the later phase, where the pulling force must be regulated while contact is maintained. In \method{}, Compliance regulates this force from the current state, whereas the baselines appear to reproduce the actions of $R_{teacher}$ without learning the underlying feedback structure.
On $T_{shelf}$, the grasp rate was 63--76\% for the baselines and 82--85\% for $R_{student}$, while extraction success after grasping was similar for Diffusion Policy (77--85\%) and $R_{student}$ (78--87\%), suggesting that the gap arises mainly in the approach phase, where the router mixes Spacing and Move (Sec.~\ref{sec:e4}).

\subsection{E2: OOD Generalization}
\label{sec:e2}

\begin{table}[t]
\caption{OOD conditions (count in parentheses) and examples (training $\rightarrow$ OOD)}
\label{tab:ood}
\centering
\footnotesize
\setlength{\tabcolsep}{3pt}
\renewcommand{\arraystretch}{1.1}
\newcommand{\oodcond}[1]{\begin{tabular}[c]{@{}l>{\raggedright\arraybackslash}p{2.55cm}@{}}#1\end{tabular}}
\begin{tabular}{@{}ccc@{}}
\toprule
Task & \oodcond{Category & Variation} & Examples \\
\midrule
$T_{tray}$  & \oodcond{Physics & Load mass~(2) \\
                         Shape & Load shape~(2) \\
                         Placement & Load position~(3), tray start~(2)}
            & \raisebox{-0.5\height}{\includegraphics[width=0.95cm]{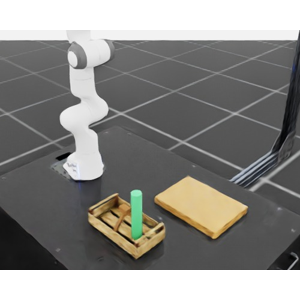}}\,$\rightarrow$\,\raisebox{-0.5\height}{\includegraphics[width=0.95cm]{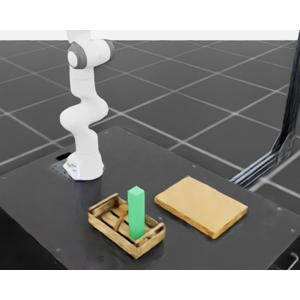}}\,\raisebox{-0.5\height}{\includegraphics[width=0.95cm]{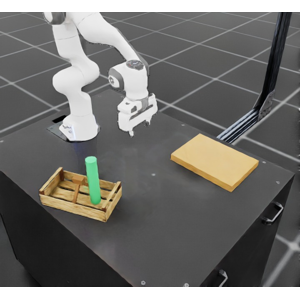}} \\
\midrule
$T_{door}$  & \oodcond{Appearance & Handle color~(4) \\
                         Physics & Damping, friction, spring~(6) \\
                         Shape & Handle tilt~(5) \\
                         Placement & Handle height~(2), hinge offset~(2)}
            & \raisebox{-0.5\height}{\includegraphics[width=0.95cm]{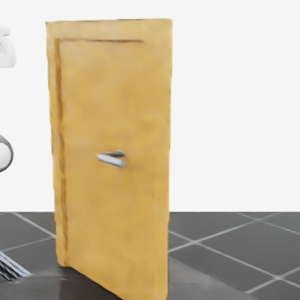}}\,$\rightarrow$\,\raisebox{-0.5\height}{\includegraphics[width=0.95cm]{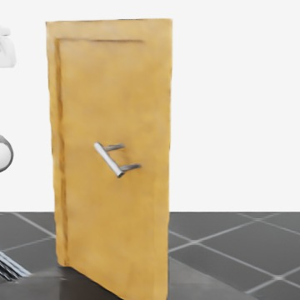}}\,\raisebox{-0.5\height}{\includegraphics[width=0.95cm]{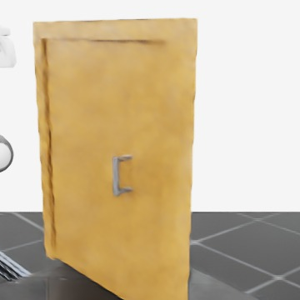}} \\
\midrule
$T_{shelf}$ & \oodcond{Physics & Post mass~(1) \\
                         Shape & Post shape~(4) \\
                         Placement & Target position~(2), spacing~(1)}
            & \raisebox{-0.5\height}{\includegraphics[width=0.95cm]{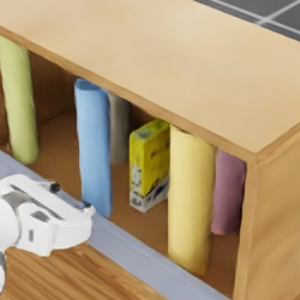}}\,$\rightarrow$\,\raisebox{-0.5\height}{\includegraphics[width=0.95cm]{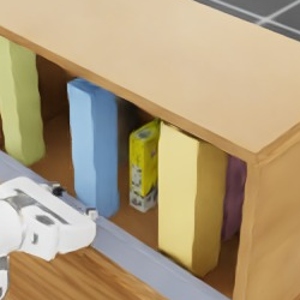}}\,\raisebox{-0.5\height}{\includegraphics[width=0.95cm]{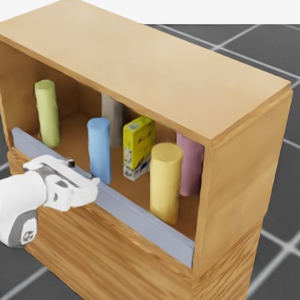}} \\
\bottomrule
\end{tabular}
\end{table}

\begin{figure}[t]
\centering
\includegraphics[width=\linewidth]{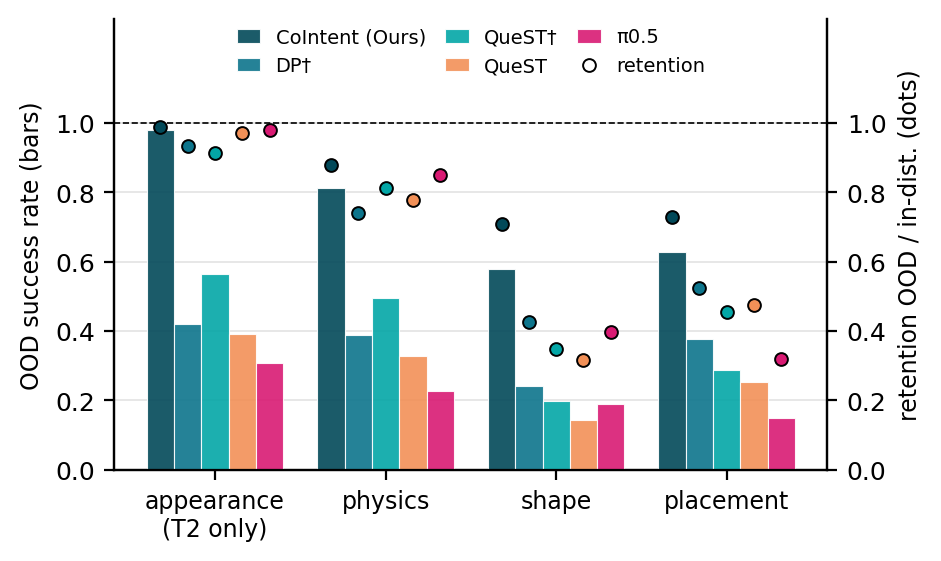}
\caption{OOD performance by category: mean OOD success rate (bars, left axis) and retention ratio (dots, right axis). Appearance applies only to $T_{door}$. $^{\dagger}$:~per-task models; the others are single models for the four tasks.}
\label{fig:ood}
\end{figure}

We evaluate 36 OOD conditions in four categories (Table~\ref{tab:ood}); when the object shape changes, \method{} and $\pi_{0.5}$ receive an instruction naming the new shape. Under appearance changes, all models nearly retain their in-distribution success rates (retention 0.91--0.99), and under changes in physical properties \method{} (0.88) and the baselines (0.74--0.85) differ only slightly (Fig.~\ref{fig:ood}). Under shape and placement changes, however, the retention of the baselines drops to 0.32--0.43 and 0.32--0.52, respectively, while \method{} retains 0.71 and 0.73. For unseen load shapes, \method{} achieves 0.96 versus at most 0.08 for the baselines, and for tilted handles 0.50 versus at most 0.25.

We interpret this difference in terms of whether the demonstrated trajectories remain valid. Appearance and physical-property changes leave the shape, pose, and goal of the manipulated object (load, handle, or target) unchanged, whereas changes in load shape, handle tilt, and placement alter them and call for new trajectories. Imitation policies mainly operate around the demonstrated trajectories, whereas in \method{} the Object Translator re-estimates the goal and the skills act toward it from the current state, leaving only the ratio to the router. Consistently, when only the post shape changes in $T_{shelf}$, leaving the object and goal intact, the baselines also retain 0.75--0.89, similar to \method{} (0.84).

\subsection{E3: Skill Library Extension}
\label{sec:e3}

\begin{table}[t]
\caption{Library extension on $T_{tray+}$}
\label{tab:e3_lib}
\centering
\footnotesize
\setlength{\tabcolsep}{3pt}
\renewcommand{\arraystretch}{1.1}
\begin{tabular}{@{}llcccc@{}}
\toprule
Stage & Added skill & $R_{teacher}$ & $w_{new}$ & $w_{stab}$ & $R_{student}$ \\
\midrule
\textcircled{\scriptsize 1} & Base (4 skills)     & 0.756$\pm$0.136 & --    & --    & 0.074$\pm$0.014 \\
\textcircled{\scriptsize 2} & \textcircled{\scriptsize 1}+Stabilize   & 0.971$\pm$0.013 & 0.123 & 0.123 & 0.784$\pm$0.042 \\
\textcircled{\scriptsize 3} & \textcircled{\scriptsize 2}+Compliance  & 0.976$\pm$0.006 & 0.008 & 0.122 & 0.772$\pm$0.035 \\
\textcircled{\scriptsize 4} & \textcircled{\scriptsize 3}+Spacing     & 0.982$\pm$0.004 & 0.013 & 0.122 & 0.791$\pm$0.027 \\
\midrule
\textcircled{\scriptsize 2}$'$  & None (+300) & 0.991 & -- & 0.112 & -- \\
\textcircled{\scriptsize 2}$''$ & None (+600) & 0.975 & -- & 0.113 & -- \\
\bottomrule
\end{tabular}

\vspace{3pt}
\parbox{\linewidth}{\raggedright\scriptsize
$w_{new}$, $w_{stab}$: mean weights of the added skill and Stabilize during transport. +300/+600: extra PPO iterations. Both routers use $T_{tray+}$ only ($R_{teacher}$ from 1{,}000 iterations, 4 seeds$\times$256 env; hence the difference from Table~\ref{tab:k1}).}
\end{table}

Starting from an $R_{teacher}$ trained on $T_{tray+}$ with only Move, Align, Grasp, and Release, we add Stabilize, Compliance, and Spacing in turn, continue training with existing skills frozen, and distill each stage into $R_{student}$ (Table~\ref{tab:e3_lib}).

\textbf{Adding a task-relevant skill.}
With the base skills only, $R_{teacher}$ reaches 0.756 with a large seed-to-seed deviation ($\pm$0.136). Adding Stabilize raises it to 0.971 with a smaller deviation, and Stabilize takes about 12\% of the weight during transport. $R_{student}$ improves from 0.074 to 0.784, close to the deployed model (0.801). We attribute this to the fact that, without Stabilize, $R_{teacher}$ must adjust the ratio of the remaining skills to the load tilt observed through privileged state, whereas with Stabilize, $R_{student}$ only imitates its weight.

\textbf{Adding less relevant skills.}
With Compliance and Spacing, which are less relevant to $T_{tray+}$, $R_{teacher}$ reaches 0.976 and 0.982, on par with controls trained for the same additional iterations without new skills (0.991, 0.975). The new skills receive weights of only 0.008 and 0.013, the share of Stabilize is preserved (0.123$\rightarrow$0.122), and $R_{student}$ stays at the level of \textcircled{\scriptsize 2} (0.772 and 0.791 vs.\ 0.784). This suggests that the router activates a new skill only when it is needed and that less relevant skills do not displace the existing mixture.

\subsection{E4: Analysis of Router Mixtures}
\label{sec:e4}

\begin{figure}[t]
\centering
\includegraphics[width=0.84\linewidth]{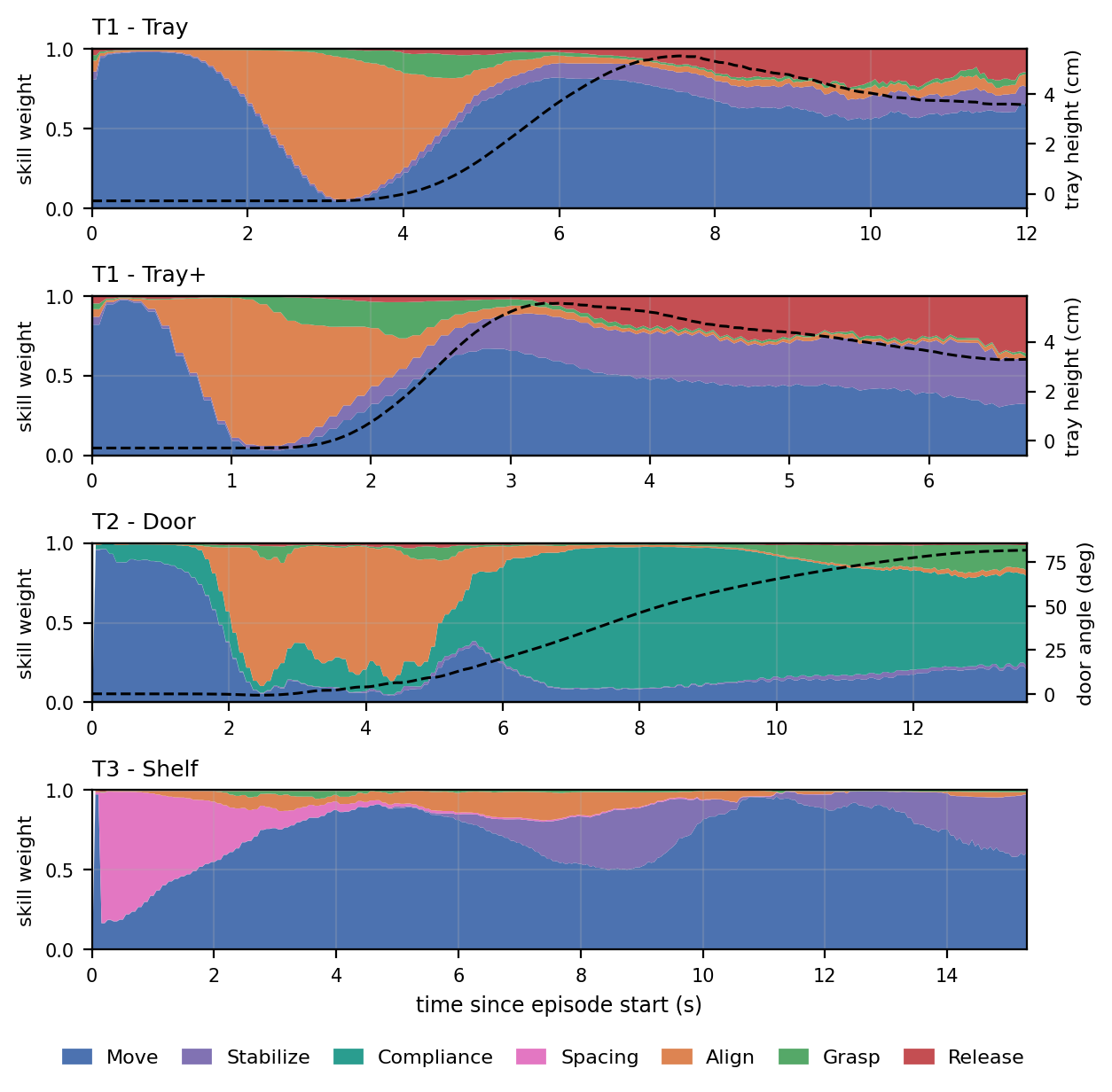}
\caption{Mean skill weights of the dense $R_{student}$ over successful first episodes (230/205/252/177 for $T_{tray}$/$T_{tray+}$/$T_{door}$/$T_{shelf}$), averaged over ongoing episodes until 85\% have ended. Dashed: tray height ($T_{tray}$), door angle ($T_{door}$).}
\label{fig:mixture}
\end{figure}

\textbf{Mixture patterns.}
Fig.~\ref{fig:mixture} shows the mean skill weights of the dense $R_{student}$. In all four tasks, the router overlaps multiple skills rather than switching between them, and the co-activated skills match the control objectives of each task: Align and Move before grasping and Stabilize and Move during transport in $T_{tray}$ and $T_{tray+}$; Compliance with a small Move weight while the door opens in $T_{door}$; and Spacing with Move early in $T_{shelf}$, after which Move gradually takes over. The router thus appears to add skills for auxiliary objectives to a primary skill and to adjust their ratio according to the state.

\textbf{Cross-task skill reuse.}
Stabilize, introduced for $T_{tray}$, is also co-activated with Move while the object is extracted in $T_{shelf}$; as it holds the observed EE orientation, the router seems to use it to steady the end-effector.

\subsection{E5: Ablation Studies}
\label{sec:ablation}

\begin{figure}[t]
\centering
\includegraphics[width=0.72\linewidth]{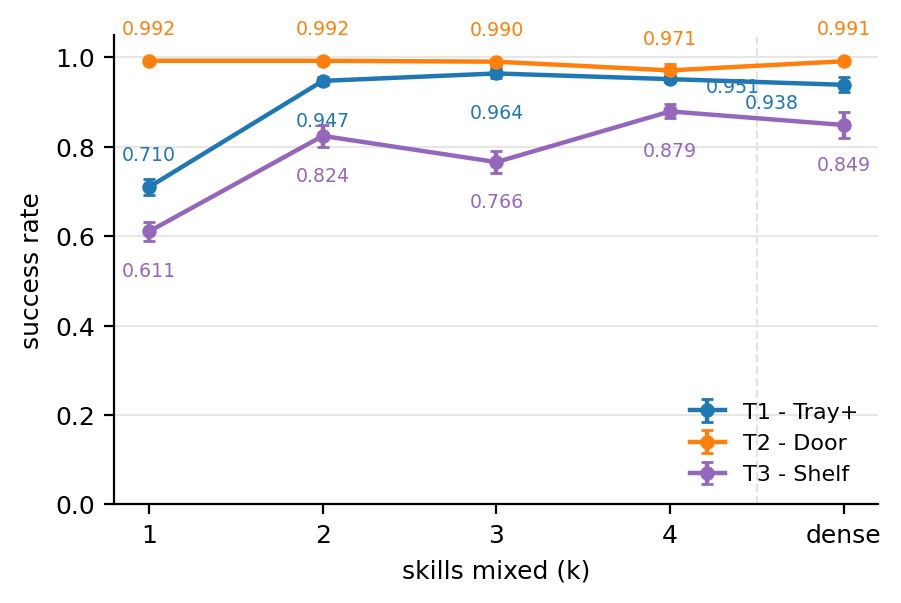}
\caption{$R_{teacher}$ success vs.\ the number of mixed skills $k$ (T1: $T_{tray+}$; 4 seeds $\times$ 256 env; error bars: 95\% CI).}
\label{fig:topk}
\end{figure}

\begin{table}[t]
\caption{Success rates of $k=1$, dense, and w/o core}
\label{tab:k1}
\centering
\footnotesize
\setlength{\tabcolsep}{3.5pt}
\renewcommand{\arraystretch}{1.1}
\begin{tabular}{@{}l cc cc c@{}}
\toprule
 & \multicolumn{2}{c}{$k=1$} & \multicolumn{2}{c}{dense} & w/o core \\
\cmidrule(lr){2-3} \cmidrule(lr){4-5} \cmidrule(lr){6-6}
Task & $R_{teacher}$ & $R_{student}$ & $R_{teacher}$ & $R_{student}$ & $R_{student}$ \\
\midrule
$T_{tray}$        & 0.962 & 0.748 & 0.973 & \textbf{0.896} & 0.000 \\
$T_{tray+}$       & 0.710 & 0.232 & 0.938 & \textbf{0.801} & 0.004 \\
$T_{door}$        & 0.992 & 0.965 & 0.991 & \textbf{0.965} & 0.535 \\
$T_{shelf}$       & 0.611 & 0.445 & 0.849 & \textbf{0.691} & 0.336 \\
\bottomrule
\end{tabular}

\vspace{3pt}
\parbox{\linewidth}{\raggedright\scriptsize
w/o core: core skills (Stabilize, Compliance, Spacing) masked in the dense $R_{student}$. $R_{teacher}$: 4 seeds$\times$256 env; $R_{student}$: 2 seeds$\times$256 env.}
\end{table}

\textbf{Number of mixed skills $k$.}
We train $R_{teacher}$ with $k=1$--$4$ and with dense routing (Fig.~\ref{fig:topk}). Success on $T_{door}$ stays at 0.971--0.992 for all $k$, whereas on $T_{tray+}$ and $T_{shelf}$ it drops sharply at $k=1$ (0.938$\rightarrow$0.710 and 0.849$\rightarrow$0.611 from dense) and recovers for $k \ge 2$ (0.947--0.964 and 0.766--0.879). We attribute this to the concurrency each task requires: $T_{door}$ has temporally separated stages, and during opening Compliance covers both hinge following and grasp retention with a small Move weight, whereas $T_{tray+}$ requires Move and Stabilize, and $T_{shelf}$ Spacing and Move, at the same time. A single-selection router neglects one objective at every switch, which even the privileged $R_{teacher}$ could not offset.

\begin{figure}[t]
\centering
\includegraphics[width=\linewidth]{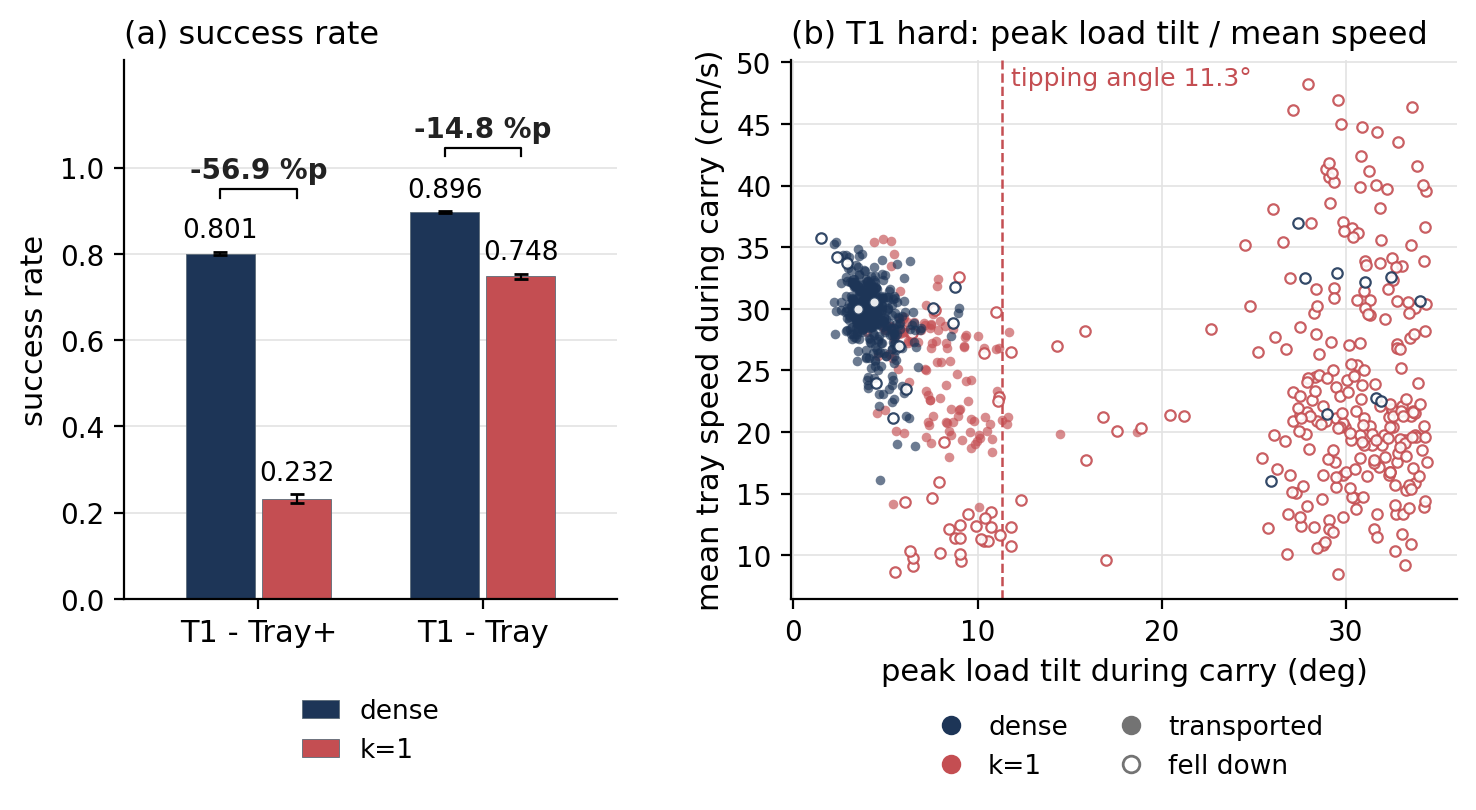}
\caption{$R_{student}$ distilled from $k=1$ and dense $R_{teacher}$. (a) Success on $T_{tray}$ and $T_{tray+}$. (b) Max.\ load tilt during transport vs.\ mean tray speed on $T_{tray+}$ (filled: success; hollow: load fell down, below 11.3$^\circ$ during placement; dashed: critical tilt angle).}
\label{fig:k1_student}
\end{figure}

\begin{figure}[t]
\centering
\includegraphics[width=\linewidth]{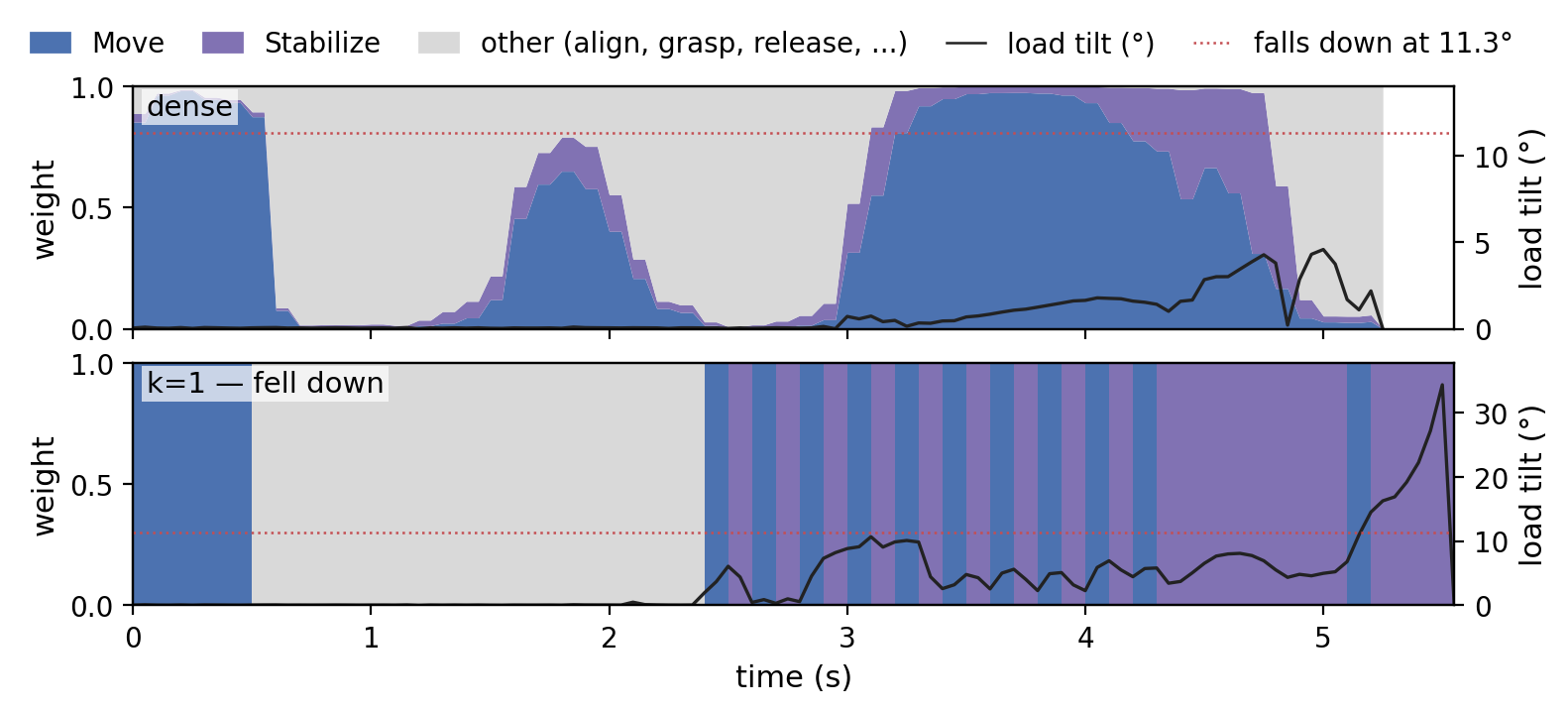}
\caption{Skill weights of $R_{student}$ and load tilt in one $T_{tray+}$ episode. Top: dense; bottom: $k=1$ (the load falls down).}
\label{fig:k1_weights}
\end{figure}

\textbf{Failure mode of single selection.}
$R_{student}$ distilled from the $k=1$ $R_{teacher}$ is 14.8\,\%p lower than dense on $T_{tray}$ (0.896$\rightarrow$0.748) and 56.9\,\%p lower on $T_{tray+}$ (0.801$\rightarrow$0.232), so the loss grows with transport speed (Fig.~\ref{fig:k1_student}a). On $T_{tray+}$ (Fig.~\ref{fig:k1_student}b), dense keeps the maximum tilt during transport at about 3--7$^\circ$ in most episodes, whereas $k=1$ often exceeds the critical tilt angle, and even its successful episodes show larger tilt and lower speed. In Fig.~\ref{fig:k1_weights}, the dense router keeps Stabilize overlapped with Move and holds the tilt below 5$^\circ$, while the $k=1$ router alternates between the two skills and the tilt oscillates and grows at every switch until the load falls down. This is likely because orientation correction stops while Move is selected and transport stops while Stabilize is selected.

\textbf{Core-skill removal.}
Masking the core skill of each task in the deployed $R_{student}$ substantially lowers the success rate on every task (Table~\ref{tab:k1}, last column); without retraining, the remaining skills cannot substitute for it.

\section{CONCLUSION}

We presented \method{}, a hierarchical control architecture that mixes Intent Skills, each specialized for one control objective, according to the state. \method{} separates goal estimation, skill composition, and control execution, learns the mixing ratio of pretrained skills with RL, and distills it into a vision-language policy, performing multiple manipulation tasks without human demonstrations. On four manipulation tasks, continuous skill mixing was more effective than sequential selection for achieving concurrent objectives, and experiments on goal changes and incremental skill addition confirmed that existing skills can be reused.

\textbf{Limitations and future work.}
Although \method{} requires no human demonstrations, the individual Intent Skills and their rewards must be designed manually. Unlike task-priority control~\cite{siciliano1991taskpriority}, the weighted sum of skill outputs does not guarantee strict priorities among objectives, and adding a new task requires joint retraining of the router to prevent performance degradation on existing tasks. These limitations may be addressed by automatic skill construction, mixing policies that account for safety constraints, and router extension based on continual learning. Finally, real-robot validation is needed, as all experiments were in simulation.

\textbf{Sim-to-real transfer.}
We plan a staged transfer that uses the modular structure of \method{} to separate the dynamics gap from the visual gap. Since the Intent Skills other than Spacing take only proprioception and the EE--goal relative pose, we will address dynamics and control discrepancies through domain randomization over object mass and friction, joint damping, PD gains, and control latency, and validate the skills on the real robot through the same differential-IK and joint-position PD control interface. The RGB-dependent modules (Object Translator, Spacing, and $R_{student}$) will be trained with randomized texture, lighting, and camera pose. Because the Object Translator outputs explicit goal poses, it can also be fine-tuned with a small number of real-world pose labels or replaced by an off-the-shelf 6D pose estimator. We will then examine the transfer of each module and evaluate the integrated policy on real manipulation tasks.

\bibliographystyle{IEEEtran}
\bibliography{IEEEctl,bibtex}

\end{document}